\documentclass[10pt,twocolumn,letterpaper]{article}

\usepackage[pagenumbers]{cvpr}

\usepackage{graphicx}
\usepackage{amsmath}
\usepackage{amssymb}
\usepackage{booktabs}
\usepackage{multirow}
\usepackage{array}
\usepackage{colortbl}
\usepackage{pifont}
\usepackage{enumitem}
\usepackage[breaklinks,colorlinks,allcolors=cvprblue]{hyperref}
\usepackage[capitalize]{cleveref}

\definecolor{cvprblue}{rgb}{0.21,0.49,0.74}
\definecolor{headshade}{HTML}{F0F4FA}
\definecolor{secshade}{HTML}{F3F5F8}
\definecolor{ourrow}{HTML}{E8F0FE}
\definecolor{subshade}{HTML}{F8FAFD}
\definecolor{cgreen}{HTML}{188038}
\definecolor{cred}{HTML}{C5221F}
\definecolor{cmuted}{HTML}{9AA0A6}

\def\confName{CVPR}
\def\confYear{2027}

\newcommand{\ours}{CADAgentBench\xspace}
\newcommand{\cmark}{\textcolor{cgreen}{\ding{51}}}
\newcommand{\xmark}{\textcolor{cmuted}{\ding{55}}}

\newcommand{\modellogo}[1]{%
  \raisebox{-0.18ex}{\includegraphics[height=0.95em]{logos/#1}}\,%
}
\newcommand{\googlelogo}{\modellogo{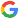}}
\newcommand{\anthropiclogo}{\modellogo{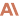}}
\newcommand{\deepseeklogo}{\modellogo{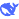}}
\newcommand{\zailogo}{\modellogo{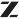}}
\newcommand{\openailogo}{\modellogo{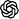}}
\newcommand{\qwenlogo}{\modellogo{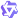}}

\makeatletter
\patchcmd{\@maketitle}{\vspace*{24pt}}{\vspace*{8pt}}{}{\PackageWarning{main}{title gap patch failed}}
\makeatother

\title{\ours: Benchmarking LLM Agents on End-to-End Mechanical Engineering Workflows}

\author{
\normalsize
Jiale Liu\textsuperscript{1,*} \quad
Guanguan Ke\textsuperscript{1} \quad
Shaokun Zhang\textsuperscript{1} \quad
Xinchen Zhang\textsuperscript{2} \quad
Huazheng Wang\textsuperscript{3,4} \quad
Qingyun Wu\textsuperscript{1,4} \\[0.3em]
\small
\textsuperscript{1}Pennsylvania State University \quad
\textsuperscript{2}Tsinghua University \quad
\textsuperscript{3}Oregon State University \quad
\textsuperscript{4}AG2.ai \\[0.2em]
\small
Project homepage: \href{https://cadagentbench.github.io}{\texttt{https://cadagentbench.github.io}}
}

\begin{document}
\twocolumn[{%
\renewcommand\twocolumn[1][]{#1}%
\maketitle
\begin{center}
    \centering
    \captionsetup{type=figure}
    \includegraphics[width=\textwidth]{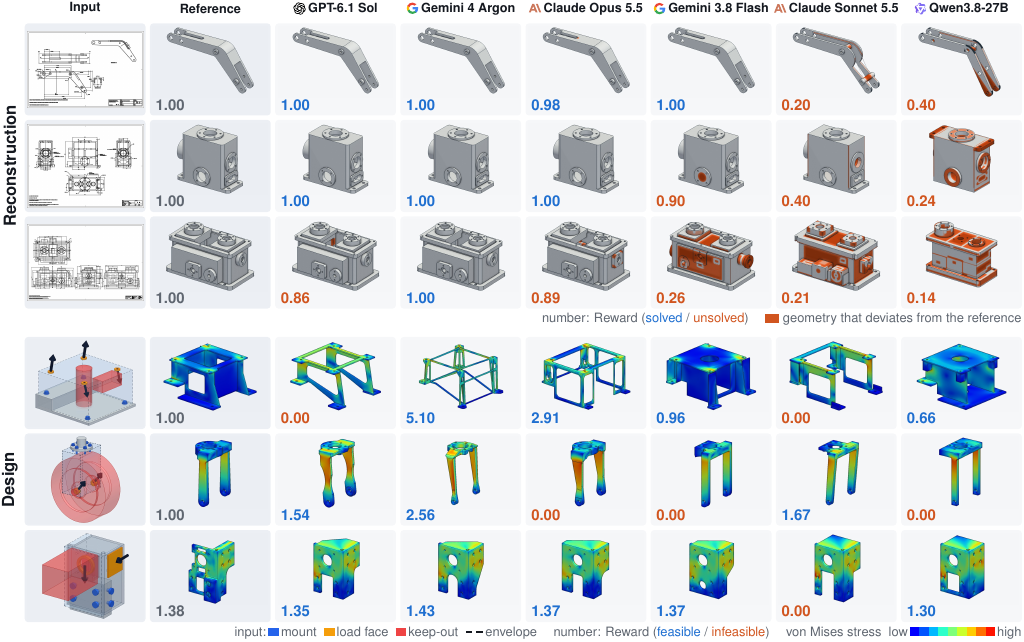}
    \captionof{figure}{\textbf{Representative tasks and outputs of six LLM agents on \ours.}
    In \textbf{Reconstruction} (top), agents reconstruct a unique true-scale 3D solid from dimensioned 2D drawings, with deviations from the reference shown in orange.
    In \textbf{Design} (bottom), agents create or lighten a load-bearing part inside a 3D envelope with mounting, keep-out, and stress constraints.
    Cell numbers report \textbf{Reward}: the average of the Mass and Visual rubrics on \ours-Recon, and Mass Efficiency on \ours-Design.}
    \label{fig:teaser}
\end{center}%
}]

{\renewcommand{\thefootnote}{}\footnotetext{\textsuperscript{*}Corresponding author: \href{mailto:jjl7199@psu.edu}{\texttt{jjl7199@psu.edu}}}}

\begin{abstract}
Large language model (LLM) agents show strong promise for automating mechanical part development, from reading drawings and standards to computer-aided design and physics simulation.
However, existing benchmarks remain fragmented, mostly testing single-turn shape generation without structural physics or relying on model-based judges.
We introduce \ours, an agentic benchmark for end-to-end mechanical engineering workflows across closed-ended reconstruction and open-ended structural design optimization.
Each task provides an interactive sandbox with 3D rendering and an in-loop solver, while an isolated rule-based verifier grades true-scale geometry and unseen load checks.
We ground 200 public tasks in real industrial parts and published standards, perturbing dimensions to limit reliance on prior knowledge and verifying task solvability.
We benchmark 11 frontier LLM agents, finding that the strongest achieves 75.0\% overall and different model families lead two different tracks.
Trajectory analysis further reveals that dense drawings remain hard despite 3D rendering, whereas design agents overfit in-loop checks and fail the final judge.
These findings provide practical guidance for the broader research community.
\end{abstract}

\section{Introduction}
\label{sec:intro}

Developing production-ready mechanical parts is time-consuming and demands specialized engineering expertise.
Beyond mastering computer-aided design (CAD) software, engineers must navigate workflows that span interpreting technical drawings and regulatory standards, modeling exact three-dimensional (3D) geometry, and running finite element simulations to verify structural strength.
Automating these end-to-end mechanical engineering workflows holds significant promise for accelerating hardware development and lowering barriers to physical design.

Recently, large language model (LLM) agents have demonstrated strong autonomy across complex, multi-step tasks, including software engineering~\cite{jimenez2024swebench,merrill2026terminalbench,ye2026codemidas,zhang24offline}, scientific research ideation and R\&D~\cite{boiko2023coscientist,mang2026frontiercs2}.
These capabilities align greatly with the iterative reasoning and design skills required of human CAD engineers.
To put these capabilities into practice, LLM agents can leverage their coding skills acquired through large-scale pretraining and post-training to use scriptable CAD kernels~\cite{cadquery,build123d}, 3D renderers, and finite element method (FEM) solvers~\cite{geuzaine2009gmsh,dhondt2004calculix} for geometric modeling, visual and physical evaluation, and iterative design refinement.
Unlocking this potential calls for realistic benchmarks that evaluate agents across end-to-end engineering workflows and guide the development of more capable systems.

However, existing benchmarks remain too fragmented to serve this role.
Most CAD and drawing benchmarks~\cite{wu2021deepcad,khan2024text2cad,rukhovich2024cadrecode,qin2025drawing2cad,joglekar2026ortho2cad} restrict evaluation to single-turn shape prediction without an interactive environment and rescale outputs to a unit box, obscuring errors in physical scale and internal geometry.
Recent agentic 3D and software benchmarks support multi-turn interaction, yet they either omit structural physics~\cite{gu2025blendergym,harness3d2026,cadworld2026,ai2026prosoftarena} or rely on model-based judges~\cite{li2026realcadbench,blenderworld2026}, raising reliability and bias concerns.
Meanwhile, engineering simulation benchmarks test solver calls on fixed geometry~\cite{mudur2025feabench} or grade designs with the exact same checks agents query during iteration~\cite{guo2025engdesign,berger2026pitl}, leaving evaluation vulnerable to in-loop overfitting.

To this end, we introduce \textbf{\ours}, an agentic benchmark for evaluating LLM agents on end-to-end mechanical engineering workflows across closed-ended reconstruction and open-ended structural design optimization (Figure~\ref{fig:teaser}).
From nearly $800$ candidate tasks, we construct $601$ verified containerized environments~\cite{harbor2026}, releasing $200$ stratified public tasks and holding out $401$ private tasks.
\ours reflects three design philosophies.
\ding{182}~\textbf{Interactive CAD and solver-in-the-loop sandbox.} Each environment pairs programmatic CAD tools with an in-loop physics solver so agents can autonomously test and refine their designs through execution feedback before submission.
\ding{183}~\textbf{Grounded in real-world engineering data.} Tasks are seeded from real industrial parts and published engineering standards while perturbing dimensions and stripping source identifiers to limit recall from prior knowledge.
\ding{184}~\textbf{Rule-based verification and task solvability.} An isolated offline verifier deterministically grades true-scale geometry and physical load margins under unseen tests. Every task also includes a verified reference solution and passes completeness checks so failures reflect agent capability rather than flawed specifications.

Evaluating $11$ frontier LLM agents on \ours shows substantial headroom, with the strongest agent reaching $75.0\%$ overall.
Different model families lead reconstruction and design, indicating that blueprint comprehension and physics-guided optimization require distinct capabilities.
Trajectory analysis further uncovers two systematic bottlenecks.
In reconstruction, agents struggle on densely dimensioned drawings even when inspecting renders of their own 3D models, pointing to multi-view constraint reading as the main hurdle.
In design, agents aggressively pare away material until in-loop solver checks barely pass, causing most failed submissions to clear visible checks yet fail final verification.
We hope \ours serves as a stepping stone toward building fully autonomous agents for end-to-end mechanical engineering workflows.
\definecolor{camb}{HTML}{B06000}
\providecommand{\pmark}{\textcolor{camb}{(\ding{51})}}
\providecommand{\na}{\textcolor{cmuted}{--}}
\begin{table*}[t]
\centering
\caption{\textbf{Comparison with CAD, 3D and engineering benchmarks.} Agentic: interactive environment for iterative execution. Input: T text, I image, D dimensioned drawing, G 3D geometry. Task: R rebuild, D design, A analysis. EG exact geometry at true scale, PH physics check of the submitted part, RB rule-based grade without a model judge, SC solvability check. \pmark\ partial, \na\ not applicable.}
\label{tab:comparison}
\small
\setlength{\tabcolsep}{9.5pt}
\renewcommand{\arraystretch}{1.1}
\begin{tabular}{@{}l l r c c c cccc@{}}
\toprule
 & & & \multicolumn{3}{c}{\textbf{Setting}} & \multicolumn{4}{c}{\textbf{Verification}} \\
\cmidrule(lr){4-6} \cmidrule(l){7-10}
Benchmark & Venue & Tasks & Agentic & Input & Task & EG & PH & RB & SC \\
\midrule
\rowcolor{secshade}[0pt][0pt]
\multicolumn{10}{@{}l@{}}{\hspace{3pt}\textit{CAD generation and reconstruction}} \\
Text2CAD~\cite{khan2024text2cad} & NeurIPS'24 & 8,000 & \xmark & T & R & \xmark & \xmark & \pmark & \xmark \\
CAD-Recode~\cite{rukhovich2024cadrecode} & ICCV'25 & 12,744 & \xmark & G & R & \xmark & \xmark & \cmark & \xmark \\
BenchCAD~\cite{zhang2026benchcad} & arXiv'26 & 17,900 & \xmark & I & R & \xmark & \xmark & \cmark & \xmark \\
Drawing2CAD~\cite{qin2025drawing2cad} & ACM MM'25 & 7,880 & \xmark & I & R & \xmark & \xmark & \cmark & \xmark \\
IterCAD~\cite{hu2026itercad} & EMNLP'26 & 1,200 & \pmark & D & R & \xmark & \xmark & \cmark & \xmark \\
RealCADBench~\cite{li2026realcadbench} & arXiv'26 & 1,770 & \pmark & T/I/D & R & \xmark & \xmark & \xmark & \pmark \\
\rowcolor{secshade}[0pt][0pt]
\multicolumn{10}{@{}l@{}}{\hspace{3pt}\textit{3D and CAD agent environments}} \\
BlenderGym~\cite{gu2025blendergym} & CVPR'25 & 245 & \pmark & I/G & R & \pmark & \xmark & \cmark & \pmark \\
3DHarnessBench~\cite{harness3d2026} & arXiv'26 & 100 & \cmark & I/G & R & \xmark & \xmark & \cmark & \xmark \\
BlenderWorld~\cite{blenderworld2026} & arXiv'26 & 223 & \cmark & T/I & D & \na & \xmark & \xmark & \pmark \\
CADWorld~\cite{cadworld2026} & arXiv'26 & 200 & \cmark & T/I & R & \cmark & \xmark & \cmark & \pmark \\
ProSoftArena~\cite{ai2026prosoftarena} & CVPR'26 & 436 & \cmark & T & R & \na & \xmark & \cmark & \cmark \\
\rowcolor{secshade}[0pt][0pt]
\multicolumn{10}{@{}l@{}}{\hspace{3pt}\textit{Engineering and physics}} \\
FEABench~\cite{mudur2025feabench} & NeurIPS-W'24 & 215 & \pmark & T & A & \na & \xmark & \pmark & \cmark \\
EngDesign~\cite{guo2025engdesign} & NeurIPS'25 & 101 & \pmark & T & D & \na & \pmark & \cmark & \cmark \\
Physics-in-the-Loop~\cite{berger2026pitl} & IJCAI'26 & 500 & \pmark & T & D & \na & \cmark & \cmark & \xmark \\
\midrule
\rowcolor{ourrow}
\textbf{\ours} & & 200 & \cmark & T/D/G & R/D & \cmark & \cmark & \cmark & \cmark \\
\bottomrule
\end{tabular}
\end{table*}

\section{Related Work}
\label{sec:related}

\subsection{CAD Generation and Reconstruction}
\label{sec:rw:cad}

Early CAD datasets such as ABC~\cite{koch2019abc}, SketchGraphs~\cite{seff2020sketchgraphs}, DeepCAD~\cite{wu2021deepcad}, and AutoMate~\cite{jones2021automate} provide large collections of sketch constraints and construction histories.
Building on these corpora, later benchmarks evaluate whether models can generate CAD programs from text prompts~\cite{khan2024text2cad,alrashedy2025cadprompt,mallis2026cadtests}, point clouds~\cite{rukhovich2024cadrecode}, or images~\cite{doris2026cadbench,zhang2026benchcad}.
LLM-based generators also produce parametric CAD sketches and programs from text and images~\cite{wu2024cadvlm,li2025cadllama,guan2025cadcoder}.
More recent methods add tool use trained with reinforcement learning~\cite{gong2026toolcad}, clarifying questions before modeling~\cite{yuan2026procad} and B-rep primitive grounding~\cite{li2026futurecad}.
A parallel line of work reconstructs CAD models from orthographic drawings, progressing from template retrieval~\cite{wang2025cad2program} and unlabeled line views~\cite{qin2025drawing2cad} to dimensioned projections~\cite{niu2026cmecad,joglekar2026ortho2cad,li2026realcadbench,lu2026omnimech} and visual editing loops~\cite{hu2026itercad}.
However, most of these benchmarks treat CAD modeling as a single-turn generation task, and they sample standard tables only to vary part dimensions~\cite{zhang2026benchcad}.
Their evaluators also rely on surface distance or bounding-box normalized overlap, which misses errors in physical scale and internal volume.
In contrast to prior drawing and image reconstruction benchmarks, \ours evaluates multi-turn LLM agents on exact B-rep solid properties at true millimeter scale and verifies solvability through full-dimensioning tests paired with blind rebuilds by state-of-the-art LLMs, as summarized in Table~\ref{tab:comparison}.

\subsection{Agentic and Physics-Grounded Evaluation}
\label{sec:rw:agent}

Execution-based benchmarks evaluate LLM agents on software maintenance~\cite{jimenez2024swebench}, command-line tasks~\cite{merrill2026terminalbench}, reinforcement learning sandboxes~\cite{ye2026codemidas}, and scientific research~\cite{mang2026frontiercs2}.
Computer-use benchmarks such as CADWorld~\cite{cadworld2026} and ProSoftArena~\cite{ai2026prosoftarena} place agents inside desktop CAD and engineering applications and then check the output files, yet their tasks prescribe the modeling operations or target dimensions rather than open-ended structural synthesis.
Agentic 3D benchmarks in Blender~\cite{du2024blenderllm,gu2025blendergym,harness3d2026,blenderworld2026} similarly evaluate scale-normalized meshes or language-model rubrics without testing load capacity.
Engineering benchmarks incorporate physical simulation through structural bracket datasets~\cite{whalen2021simjeb}, solver tasks~\cite{mudur2025feabench}, domain design problems~\cite{guo2025engdesign}, and mechanism or rule checks~\cite{zhang2026funcad,berger2026pitl}.
However, existing simulation benchmarks either test solver operation rather than part synthesis or check designs without an FEM analysis of each submitted part.
Topology optimization~\cite{bendsoe2003topology,sigmund2001_99line} computes a material layout once an engineer has formulated the loads, and learned generators such as TopoDiff~\cite{maze2023topodiff} approximate this layout on 2D grids.
Each topology optimization run still requires hundreds of FEM solves on a voxel grid, and it leaves an engineer to convert the density field into a manufacturable CAD solid.
\ours-Design instead asks an agent to satisfy load cases derived from published engineering standards and deliver an editable 3D B-rep solid verified under unseen load perturbations.

\section{\ours}
\label{sec:method}

\ours evaluates whether LLM agents can carry out the end-to-end mechanical engineering workflow, from reading a specification to delivering a part that is exact at true scale and carries its required loads.
Two tracks cover the two halves of this workflow, reproducing a specified part and designing a new one, and both run in the same interactive sandbox with offline rule-based grading.

\begin{figure*}[t]
    \centering
    \includegraphics[width=\textwidth]{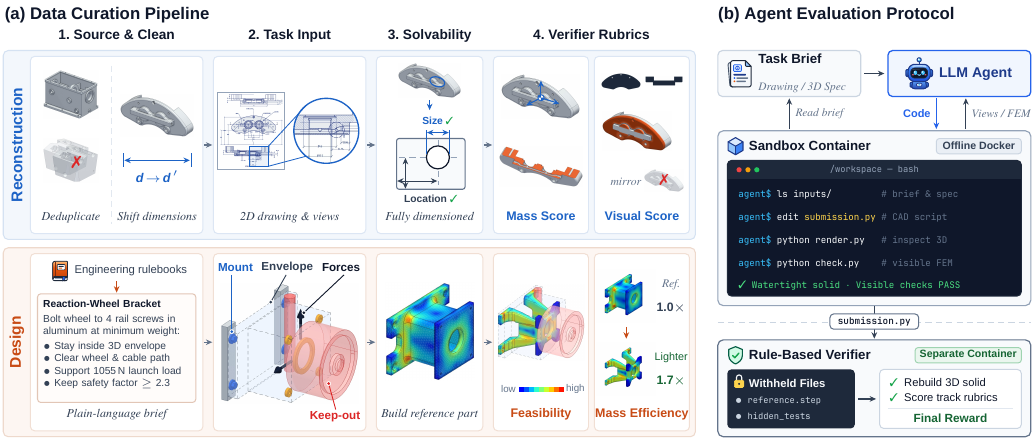}
    \caption{\textbf{Data curation and agent evaluation in \ours.}
    \textbf{(a) Data Curation Pipeline:} \ours-Recon (top) and \ours-Design (bottom) follow four aligned stages for data curation.
    \textbf{(b) Agent Evaluation Protocol:} the LLM agent reads the task brief and iterates on CAD code and self-verification inside an offline sandbox, while a separate rule-based verifier container grades the submission against withheld references and hidden tests.}
    \label{fig:pipeline}
\end{figure*}

\subsection{Sandbox and Evaluation Protocol}
To support iterative engineering workflows, we package every task inside an isolated Docker container~\cite{harbor2026}.
Inside this sandbox, agents write parametric CAD code~\cite{build123d,cadquery} and render multi-view images to visually inspect the 3D solids they build.
On \ours-Design, we additionally equip the sandbox with an FEM solver~\cite{geuzaine2009gmsh,dhondt2004calculix} and an in-loop checker that evaluates visible geometric and load requirements during iteration.
The agent submits a Python script that builds a single solid before the time limit expires.
After the episode, a deterministic rule-based verifier, the \textbf{final judge}, rebuilds this solid in a separate offline container and grades it against the withheld references.

\subsection{\ours-Recon}
\label{sec:blueprint_method}

Reconstruction is a \textbf{closed-ended} track that tests whether agents can read a dimensioned multi-view engineering drawing and rebuild the part it specifies.
Each drawing defines exactly one correct solid, and the agent must reproduce every feature at true millimeter scale.

\paragraph{Data Curation.}
To pair realistic mechanical geometry with clean ground-truth models, we curate parts from two complementary sources: public-domain industrial assemblies~\cite{jones2021automate} and multi-section castings modeled after classic machine-drawing textbooks.
We choose boundary representation (B-rep) solids as our ground-truth format because it is the industrial CAD standard that preserves exact analytic surfaces and internal features without mesh discretization error.
We deduplicate repeated assembly components and filter out trivial plates or invalid bodies to retain distinct single-solid parts.
To maximally avoid LLMs recalling from pretraining knowledge, we strip all source part names and perturb driving dimensions such as bore diameters and wall thicknesses on textbook castings.
For each curated solid, we run hidden-line removal and planar cross-sectioning in the CAD kernel~\cite{build123d} to project dimensioned orthographic and section sheets, providing only the rendered 2D views in the sandbox while withholding the underlying 3D solid for offline verification.

\paragraph{Rule-Based Verifier.}
Many CAD benchmarks grade similarity to the golden reference only by comparing sampled surface points on rescaled shapes, which can hide errors in physical size and internal cavities.
To address these gaps, we designed a rule-based verifier that grades two complementary rubrics:
\begin{itemize}[leftmargin=*,nosep]
    \item \textbf{Mass score} $S_{\text{mass}}$ evaluates volumetric and internal-feature alignment at true physical scale, catching size errors and missing internal cavities. It compares features like center of mass, principal moments of inertia, etc. We defer details to Appendix~\ref{sec:supp_metrics}.
    \item \textbf{Visual score} $S_{\text{visual}}$ evaluates surface-level geometric similarity and spatial alignment. It combines silhouette overlap across orthographic and section views with two-way surface distance between the submission and the reference answer.
\end{itemize}
Because a mirrored part keeps the volume and principal moments of the original, the verifier also checks the signs of the off-diagonal products of inertia to detect reflection.
A task counts as \textbf{Solved} only when an unmirrored solid reaches at least $0.95$ on both $S_{\text{mass}}$ and $S_{\text{visual}}$.

\paragraph{Solvability Verification.}
Automated 2D projection is not always invertible. Projected views can omit a driving dimension or obscure an internal feature behind overlapping lines, making the task unsolvable.
To guarantee solvability, we first enforce full dimensioning~\cite{asme2018y145} by testing that every geometric feature carries both its size and its location on the drawing.
In addition, to ensure visual readability, we use state-of-the-art LLMs available during curation to run blind rebuilds from the rendered sheets alone under an unrestricted budget, repairing any sheet whose views remain ambiguous.

\subsection{\ours-Design}
\label{sec:design_method}

\ours-Design is an \textbf{open-ended} track that tests whether agents can design a load-bearing part with physics simulation in the loop.
Each task asks for the lightest part that carries specified loads, starting from an empty design space or, in Lightweighting tasks, from an existing part, so many different shapes can succeed and the verifier tests load capacity rather than shape.

\paragraph{Task Sourcing and Construction.}
Building a design task requires pairing realistic physical constraints and executable load tests.
To keep these constraints faithful to real service conditions, we draw quantitative load and geometry rules from published engineering standards and competition rulebooks across $55$ domains. These sources include Formula Student and Baja SAE vehicle rules alongside NASA and CubeSat standards~\cite{fsrules2026,bajasae2026,gsfc2021gevs,cubesat2022cds} and US federal regulations.
Starting from a rule in one of these documents, we translate the constraint into two task components.
\begin{itemize}[leftmargin=*,nosep]
    \item \textbf{3D workspace and brief.} We construct a 3D envelope with keep-out zones and mounting
    interfaces where loads enter the part. We also write the requirement text in plain language without naming
    the source standard so agents recall minimally from parametric knowledge.
    \item \textbf{Visible and held-out load cases.} We expose the standard's nominal load cases in the sandbox so agents can iterate with the in-loop FEM checker. From a fixed template, we also derive \textbf{held-out load cases} for the final judge by applying $10\%$ overloads or directional shifts, informing agents in the brief that unseen perturbations apply.
\end{itemize}

\paragraph{Rule-based Grading.}
We grade each submission in two stages, where a part must pass all feasibility tests before its weight is scored by \textbf{Mass Efficiency} $R$,
\begin{equation}
    R = \frac{m_{\text{ref}}}{m} \cdot \mathbb{I}[\text{feasible}],
    \label{eq:mass_efficiency}
\end{equation}
where $m$ is the submitted part's mass and $m_{\text{ref}}$ is the mass of a verified reference part (or the starting baseline solid on Lightweighting tasks).
\begin{enumerate}[leftmargin=*,nosep]
    \item \textbf{Feasibility.}
    First, the part must form a single closed 3D solid that stays inside the allowed envelope and clears all keep-out zones.
    Next, our FEM verifier simulates every visible and held-out load case to confirm that structural strength meets the required \textbf{safety factor}. Because single-node von Mises stress diverges at sharp re-entrant corners as the mesh is refined, we linearize stress across load-carrying cross-sections following ASME pressure-vessel design practice~\cite{asme2023bpvc}. Since agents can submit any shape, the verifier locates these sections on the submitted mesh itself instead of predefined planes. When standards require it, we additionally check deflection limits, buckling, and natural frequency. Appendix~\ref{sec:supp_fem} provides further implementation details.
    \item \textbf{Mass Efficiency.}
    Any infeasible part receives $R = 0$, whereas a feasible part scores $1.0$ at the reference mass
    $m_{\text{ref}}$ and exceeds $1.0$ when lighter.
\end{enumerate}

\paragraph{Solvability Verification.}
Strict envelope bounds and multi-case safety factors can conflict or leave designs sensitive to mesh discretization.
We therefore build an explicit reference CAD solid for every \ours-Design task and admit the task only after this reference satisfies every visible and held-out requirement on both the default mesh and a refined half-size mesh, verified by a manual review of its governing cross-sections.
We also validate our FEM pipeline against analytical NAFEMS benchmarks within $1.5\%$ and SimJEB stress fields~\cite{whalen2021simjeb} at $r = 0.988$. Details are provided in Appendix~\ref{sec:supp_metrics}.

\subsection{Benchmark Statistics}
\label{sec:curation}

\begin{figure}[t]
    \centering
    \includegraphics[width=\linewidth]{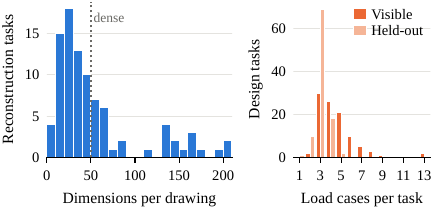}
    \caption{\textbf{Statistics of \ours.} The left panel counts the printed dimensions on the Reconstruction drawings that have a machine-readable dimension record. The right panel counts the visible and held-out load cases of each Design task.}
    \label{fig:stats}
\end{figure}

We start from about $450$k public CAD parts~\cite{jones2021automate} and the requirement clauses of engineering standards in $55$ domains.
We then screen out invalid, duplicate and trivial parts, which leaves about $800$ candidate tasks.
Next, we build each candidate into a sandbox task and discard about $200$ that fail our solvability or quality checks, which leaves $601$ verified tasks, as detailed in Appendix~\ref{sec:supp_funnel}.
To keep evaluation affordable, we select $200$ of these tasks stratified by difficulty, and keep the rest as private tasks.
As shown in Figure~\ref{fig:stats}, Reconstruction drawings carry a median of $35$ dimensions and up to $208$.
Design tasks specify a median of $4$ visible load cases alongside 3D envelope and keep-out constraints.

\subsection{Preventing Benchmark Exploit}
\label{sec:reward_hacking}
Giving LLM agents shell and tool access introduces incentives to exploit the verifier and the sandbox rather than solving the task. We design two safeguards against exploitation:
\begin{itemize}[leftmargin=*,nosep]
    \item \textbf{Adversarial perturbations fail verification.} On reconstruction tasks, we perturbed each reference solid with dimension errors or missing features and adding hand-built counterexamples across tasks. None of these are graded as Passed. We also ensure that empty scripts score at most $0.006$ on Reconstruction and $0$ on Design.
    \item \textbf{Strict isolation and post-hoc trajectory inspection.} We keep all reference solids and held-out load cases out of the agent sandbox and run the verifier in a separate offline container. Post-hoc inspection of agent trajectories identified $47$ attempts to search the filesystem, and none reached any reference or grading file.
\end{itemize}

\section{Experiments}
\label{sec:experiments}

\subsection{Experiment Setup}
\label{sec:exp_setup}

\paragraph{Models.}
We evaluate both proprietary and open-weight frontier models on \ours.
Across Google, OpenAI, and Anthropic, we test \textbf{Gemini 4 Argon}, \textbf{Gemini 3.8 Flash}, \textbf{GPT-6.1 Sol}, \textbf{GPT-6.1 Terra}, \textbf{Claude Opus 5.5}, \textbf{Claude Sonnet 5.5}, and \textbf{Claude Haiku 4.5}.
Among open-weight models, \textbf{DeepSeek V4.1 Flash}, \textbf{GLM-5.3-Flash}, and \textbf{Qwen3.8-27B} accept images, whereas \textbf{DeepSeek V4-Pro} accepts text only.
We therefore evaluate this text-only model on Design alone, where task specifications and starting solids are provided in text and code.

\paragraph{Harnesses.}
Following Terminal-Bench~\citep{merrill2026terminalbench}, we treat each model and its harness together as one agent, since providers increasingly train models inside their own harnesses.
Each proprietary model runs in its provider's native harness as grouped in Table~\ref{tab:leaderboard}, while open-weight models run in Terminus-2~\citep{merrill2026terminalbench}.
All harnesses share the same sandbox and software stack.
Every task runs in an identical isolated container with two vCPUs, 8~GB of memory, and a time budget of one hour for Reconstruction and two hours for Design.
Agents have no internet access other than system package mirrors for installing dependencies.

\paragraph{Metrics.}
On Reconstruction, we report the \textbf{Solved} rate, the mean Mass and Visual scores, and their average as the \textbf{Reward}.
On Design, we report the \textbf{Feasible} rate and the mean \textbf{Reward}, which is the Mass Efficiency $R$ of Equation~\ref{eq:mass_efficiency}.
\textbf{Overall} averages the Solved and Feasible rates across both tracks, and \textbf{Time} reports the mean wall-clock time spent to solve a task in minutes.

\begin{table*}[t]
\centering
\caption{\textbf{Main results on \ours, grouped by agent harness.} Best results across all models are in \textbf{bold} and second-best are \underline{underlined}. $^{\dagger}$Text-only model, evaluated on \ours-Design only.}
\label{tab:leaderboard}
\small
\setlength{\tabcolsep}{6.5pt}
\renewcommand{\arraystretch}{1.12}
\newcommand{\up}{\,{\color{black!55}$\uparrow$}}\newcommand{\dn}{\,{\color{black!55}$\downarrow$}}
\begin{tabular}{@{}l c ccc cc c@{}}
\toprule
 & \textbf{Overall} & \multicolumn{3}{c}{\textbf{Reconstruction}} & \multicolumn{2}{c}{\textbf{Design}} & \textbf{Efficiency} \\
\cmidrule(lr){2-2} \cmidrule(lr){3-5} \cmidrule(lr){6-7} \cmidrule(l){8-8}
\textbf{Model} & Success (\%)\up & Mass\up & Visual\up & Solved (\%)\up & Feasible (\%)\up & Reward\up & Time (m)\dn \\
\midrule
\rowcolor{secshade}[0pt][0pt]
\multicolumn{8}{@{}l@{}}{\hspace{3pt}\textit{Harness: Antigravity}} \\
\addlinespace[1pt]
\googlelogo Gemini 4 Argon & \textbf{75.0} & 0.918 & 0.916 & \textbf{89.0} & 61.0 & \textbf{1.082} & 60.9 \\
\googlelogo Gemini 3.8 Flash & 51.0 & 0.759 & 0.755 & 47.0 & 55.0 & 0.619 & 53.3 \\
\addlinespace[3pt]
\rowcolor{secshade}[0pt][0pt]
\multicolumn{8}{@{}l@{}}{\hspace{3pt}\textit{Harness: Codex}} \\
\addlinespace[1pt]
\openailogo GPT-6.1 Sol & \underline{73.0} & \textbf{0.995} & \textbf{0.961} & \underline{76.0} & \textbf{70.0} & \underline{1.054} & 26.4 \\
\openailogo GPT-6.1 Terra & 62.0 & 0.930 & 0.886 & 62.0 & \underline{62.0} & 0.738 & 21.6 \\
\addlinespace[3pt]
\rowcolor{secshade}[0pt][0pt]
\multicolumn{8}{@{}l@{}}{\hspace{3pt}\textit{Harness: Claude Code}} \\
\addlinespace[1pt]
\anthropiclogo Claude Opus 5.5 & 63.0 & \underline{0.980} & \underline{0.922} & 65.0 & 61.0 & 0.994 & 44.1 \\
\anthropiclogo Claude Sonnet 5.5 & 26.5 & 0.673 & 0.689 & 30.0 & 23.0 & 0.322 & 38.1 \\
\anthropiclogo Claude Haiku 4.5 & 0.5 & 0.100 & 0.139 & 1.0 & 0.0 & 0.000 & 22.7 \\
\addlinespace[3pt]
\rowcolor{secshade}[0pt][0pt]
\multicolumn{8}{@{}l@{}}{\hspace{3pt}\textit{Harness: Terminus-2}} \\
\addlinespace[1pt]
\deepseeklogo DeepSeek V4.1 Flash & 34.0 & 0.211 & 0.210 & 20.0 & 48.0 & 0.509 & 67.8 \\
\qwenlogo Qwen3.8-27B & 13.5 & 0.181 & 0.220 & 6.0 & 21.0 & 0.247 & 84.1 \\
\zailogo GLM-5.3-Flash & 11.0 & 0.208 & 0.263 & 11.0 & 11.0 & 0.124 & 81.5 \\
\deepseeklogo DeepSeek V4-Pro$^{\dagger}$ & \textcolor{cmuted}{--} & \textcolor{cmuted}{--} & \textcolor{cmuted}{--} & \textcolor{cmuted}{--} & 21.0 & 0.225 & 90.8 \\
\bottomrule
\end{tabular}
\end{table*}

\subsection{Main Results}
\label{sec:main_results}

\paragraph{Frontier agents remain far from saturating \ours.}
Table~\ref{tab:leaderboard} reports results for all 11 agents, grouped by harness.
Gemini 4 Argon and GPT-6.1 Sol lead at 75.0\% and 73.0\% overall yet still fail roughly one task in four.
Held-out load cases are essential to preventing Design saturation, lowering top feasibility from 98.0\% on visible checks alone to 70.0\% at the final judge while preserving model rankings.
Performance spans down to 0.5\% for Claude Haiku 4.5, and even within Claude Code alone Claude Opus 5.5 reaches 63.0\% versus 26.5\% for Claude Sonnet 5.5.

\paragraph{Drawing reconstruction and design optimization require different capabilities.}
Although Gemini 4 Argon and GPT-6.1 Sol reach similar overall scores, their track rankings reverse.
Gemini 4 Argon solves the most drawings at 89.0\%, driven largely by dense textbook castings (Section~\ref{sec:blueprint_analysis}), whereas GPT-6.1 Sol leads Design feasibility at 70.0\%.
Reading dense multi-view drawings and iterating with an FEM solver thus rely on distinct capabilities that no single model dominates.

\paragraph{Open-weight models are more competitive on Design than on Reconstruction.}
Among open-weight models, DeepSeek V4.1 Flash leads at 34.0\% overall.
Its solved rate on \ours-Recon is only 20.0\%, yet its feasible rate on \ours-Design reaches 48.0\%, surpassing Claude Sonnet 5.5.
We hypothesize that this gap stems from feedback density. In Design, the in-loop solver returns a numerical margin after each revision, providing clear signals for iterative refinement. Meanwhile, Reconstruction offers no such quantitative signal and demands accurate multi-view drawing reading from the start.

\paragraph{Passing load checks does not imply better lightweight design.}
Feasibility records only whether a part survives every check, whereas Reward also credits feasible designs that use less material than the reference.
Gemini 4 Argon, Claude Opus 5.5, and GPT-6.1 Terra achieve nearly identical Design feasibility at 61.0--62.0\%, yet their Reward spans from 1.082 down to 0.738.
Meeting structural strength limits and trimming excess material thus remain distinct challenges even among frontier agents.

\subsection{Further Analysis}
\label{sec:further}
\label{sec:cost}

\begin{figure}[t]
    \centering
    \includegraphics[width=\linewidth]{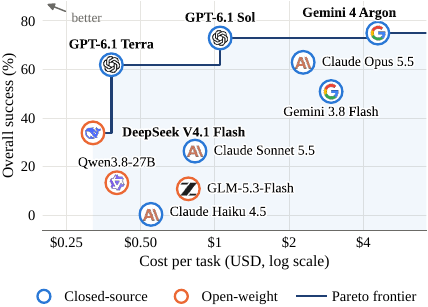}
    \caption{\textbf{Cost against overall success.} Cost is the mean API cost per task. We use the provider's pricing for proprietary models, and DeepInfra's pricing for open-source models.}
    \label{fig:pareto}
\end{figure}

\begin{table}[t]
\centering
\caption{\textbf{Input study on the ablation subset of Reconstruction tasks.} Task is unsolvable without the visual drawing. Giving Opus 5.5 the dimensions as text or the vector file raises its Solved rate from 71.8\% to 79.5\% and 84.6\%, whereas Sonnet 5.5 does not improve. The shaded row is the default benchmark setting.}
\label{tab:blueprint_ablation}
\small
\setlength{\tabcolsep}{5.0pt}
\renewcommand{\arraystretch}{1.16}
\resizebox{\linewidth}{!}{%
\begin{tabular}{l cc cc}
\toprule
 & \multicolumn{2}{c}{\anthropiclogo \textbf{Claude Opus 5.5}} & \multicolumn{2}{c}{\anthropiclogo \textbf{Claude Sonnet 5.5}} \\
\cmidrule(lr){2-3} \cmidrule(lr){4-5}
\multirow{-2}{*}{\textbf{Agent Input}} & \textbf{Solved} & \textbf{Reward} & \textbf{Solved} & \textbf{Reward} \\
\midrule
No drawing, text brief only & 0.0\% & 0.111 & 0.0\% & 0.123 \\
\rowcolor{secshade}
Drawing image & 71.8\% & 0.918 & \textbf{30.8\%} & 0.725 \\
Drawing + dimensions as text & 79.5\% & 0.953 & 23.1\% & \textbf{0.737} \\
Drawing + vector file (DXF) & \textbf{84.6\%} & \textbf{0.960} & 24.4\% & 0.706 \\
\bottomrule
\end{tabular}%
}
\end{table}

\paragraph{Most success comes at moderate cost.}
Figure~\ref{fig:pareto} plots mean API cost per task against overall success, where four models form the Pareto frontier.
GPT-6.1 Terra reaches 62.0\% at \$0.38 per task, nearly matching the far costlier Claude Opus 5.5.
At the top of the frontier, Gemini 4 Argon and GPT-6.1 Sol achieve comparable success while Gemini 4 Argon costs more than four times as much per task.
Wall-clock runtime in Table~\ref{tab:leaderboard} follows a similar pattern, as GPT-6.1 Sol finishes in 26.4 minutes per task compared with 60.9 minutes for Gemini 4 Argon.

\paragraph{Structured drawing inputs benefit only strong agents.}
To test what bottlenecks agents on Reconstruction, we evaluate Claude Opus 5.5 and Claude Sonnet 5.5 across four input types on a stratified subset of 78 tasks.
As shown in Table~\ref{tab:blueprint_ablation}, removing the drawing drops both models to 0.0\%, confirming that text briefs alone provide no shortcut cues.
Supplying parsed dimensions or exact DXF vectors lifts Claude Opus 5.5 from 71.8\% to 84.6\%, showing that raster sheet reading accounts for nearly half of its failures.
Still, Opus misses 15.4\% of tasks even with exact vectors and Sonnet 5.5 remains near 23--31\%, indicating that 3D spatial reasoning and CAD construction remain critical.

\section{Behavior Analysis}
\label{sec:analysis}

We next analyze the trajectories to understand how agents work on the two tracks and why they fail.
We partition each trajectory into four stages, namely input reading, CAD coding, FEM checks and render inspection, with the full rules, per-model statistics and case studies in Appendix~\ref{sec:supp_behavior}.

\begin{figure}[t]
    \centering
    \includegraphics[width=\linewidth]{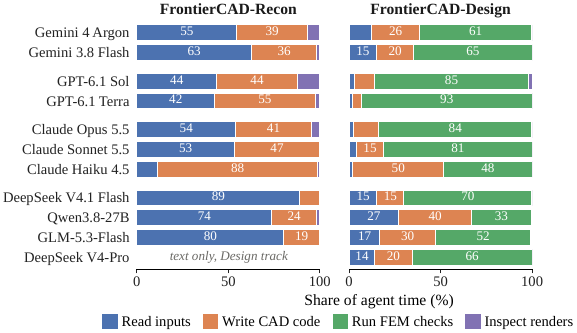}
    \caption{\textbf{Share of agent time per work stage.} Each bar averages the runs of one agent over the 100 tasks of a track.}
    \label{fig:workflow}
\end{figure}

\begin{figure}[t]
    \centering
    \includegraphics[width=\linewidth]{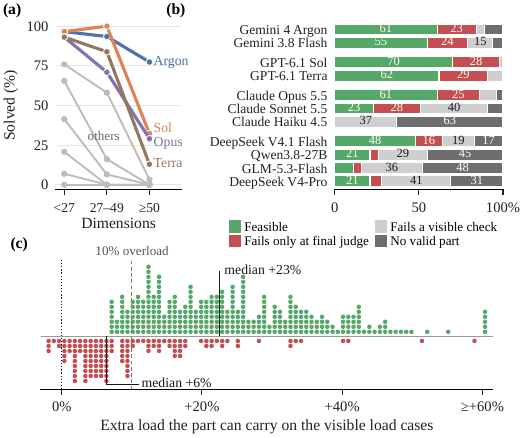}
    \caption{\textbf{Failure modes.} (a) Solved rate by the number of dimensions on the drawing. (b) Outcome of every \ours-Design run. (c) Distribution of the five strongest agents' \ours-Design submissions by the extra load that each part could carry before it fails a visible load case.}
    \label{fig:failure}
\end{figure}

\subsection{Agent Workflow}
\label{sec:behavior_duality}

\paragraph{Strong agents self-verify extensively before submission.}
Figure~\ref{fig:workflow} shows that verification takes a large share of agent time, and its form follows the feedback that each track offers.
On Design, self-verification means simulation, and the five strongest design agents run the in-loop FEM verifier on their final part after the last edit in at least 92\% of runs.
On Reconstruction, self-verification is visual, as stronger agents crop single views of the drawing and render their own part to compare it with the sheet.
Gemini 4 Argon and GPT-6.1 Sol render their own part in about two thirds of runs, whereas Claude Sonnet 5.5, Claude Haiku 4.5 and DeepSeek V4.1 Flash never do self-verification.

\subsection{Failure Modes}
\label{sec:blueprint_analysis}
\label{sec:design_analysis}

\paragraph{Reconstruction fails on dense drawings.}
Figure~\ref{fig:failure}a groups the \ours-Recon drawings into three tiers by their number of dimensions.
The four strongest agents solve over 93\% of the sparsest drawings, yet GPT-6.1 Sol and Claude Opus 5.5 solve only 32.3\% and 29.0\% of dense ones.
A typical cause is a dimension attached to the wrong feature, which still looks plausible in a coarse render of the part.
Gemini 4 Argon is the exception and keeps most of its accuracy on dense drawings, which matches the extra time it spends on them as Appendix~\ref{sec:supp_behavior} shows.

\paragraph{Weak design agents fail to build valid solids.}
Figure~\ref{fig:failure}b divides the \ours-Design runs of each agent into four outcomes.
Claude Haiku 4.5 produces no valid part in 63\% of runs, and GLM-5.3-Flash and Qwen3.8-27B fail in the same way in nearly half of their runs.
These agents stall on CAD kernel errors and keep-out violations, so they rarely reach the solver feedback that drives design improvement.
In contrast, strong agents like Gemini 4 Argon and GPT-6.1 always produce a valid solid.

\paragraph{Strong design agents over-optimize to the visible checks.}
Strong agents trim each part until it barely passes the checks they can run, leaving little reserve for off-nominal loads.
As a result, about two thirds of the failures of the five strongest design agents pass every visible check and fail only at the final judge.
Figure~\ref{fig:failure}c shows why, as these failed submissions carry a median of only 6\% extra load before violating a visible load case.
Feasible parts instead keep a 23\% reserve, leaving enough margin for the 10\% held-out overloads.

\section{Conclusion}
\label{sec:conclusion}

We present \ours, an agentic benchmark that evaluates LLM agents on end-to-end mechanical engineering workflows across closed-ended part reconstruction and open-ended structural design.
The benchmark grounds solvable tasks in real industrial parts and published standards, pairing interactive CAD and solver-in-the-loop sandboxes with isolated rule-based verification.
Evaluating $11$ frontier LLM agents reveals substantial headroom, with different model families leading reconstruction and design.
Trajectory analysis shows that reading dense drawings remains a key bottleneck despite extensive self-verification, and agents frequently overfit in-loop checks and fail final verification.
We hope \ours will serve as a rigorous foundation for developing capable agents in real-world mechanical engineering.

\section*{LLM Usage Statement}
The research idea and benchmark design of \ours are the original work of the authors.
Beyond the models evaluated in our experiments, we used LLMs to assist with data sourcing, converting task candidates into sandboxed tasks, and polishing the writing.

{
    \small
    \bibliographystyle{ieeenat_fullname}
    \bibliography{main}
}

\clearpage
\appendix

We organize the appendix in the following order: 
\begin{itemize}[leftmargin=*,nosep]
    \item Appendix~\ref{sec:supp_funnel} details how we build \ours, from the source data to the task subsets of each track.
    \item Appendix~\ref{sec:supp_metrics} specifies both graders, the held-out load cases, and the checks that validate the verifier.
    \item Appendix~\ref{sec:supp_eval} describes the sandbox, the final judge, the agent harness configurations, and per-task step and token metrics.
    \item Appendix~\ref{sec:supp_results} reports results by subset, the effect of held-out load cases, and robustness checks on \ours-Recon.
    \item Appendix~\ref{sec:supp_behavior} gives the rules and detailed per-model statistics behind the behavior analysis together with sequential trace case studies.
    \item Appendix~\ref{sec:supp_workspace} presents an example of the task workspace inside a \ours task and its final judge.
\end{itemize}

\section{Benchmark Construction Details}
\label{sec:supp_funnel}

\subsection{From Source Data to Tasks}

Table~\ref{tab:funnel} traces how candidate tasks become the verified pool and the public benchmark of $200$ tasks.
For \ours-Recon, automatic screening first reduces the $451{,}967$ parts of AutoMate~\cite{jones2021automate} to $25{,}745$ valid, distinct, and non-trivial parts.
The screen removes catalogue parts such as fasteners and bearings, broken or multi-body solids, near-duplicates, and shapes that one view and a thickness would fully define.
We then rank the remaining parts by geometric complexity and draw $3{,}000$ candidates across part classes for conversion into drawing tasks.
For \ours-Design, each candidate instead starts from a requirement clause in a published standard or rulebook.

During construction, most dropped candidates either carry geometry that a drawing cannot fully specify or admit no reference design that meets every requirement.
Typical examples of the first kind are free-form surface patches and sub-millimeter slivers, which no printed dimension can pin down.
Smaller groups of candidates cite requirements that their source does not state, or duplicate an existing task.
After the build, a final drawing check removes eight more \ours-Recon tasks, mostly for projection defects such as stray hidden lines or an undimensioned feature.

To make evaluation feasible, we draw $100$ tasks per track from the $601$ verified tasks and keep the rest as private tasks.

\begin{table}[h]
\centering
\caption{\textbf{Number of tasks at each construction stage.}}
\label{tab:funnel}
\small
\setlength{\tabcolsep}{4pt}
\renewcommand{\arraystretch}{1.15}
\resizebox{\linewidth}{!}{%
\begin{tabular}{@{}lrrr@{}}
\toprule
\rowcolor{headshade}
\textbf{Construction Stage} & \textbf{\ours-Recon} & \textbf{\ours-Design} & \textbf{Total} \\
\midrule
Candidate tasks & 606 & 187 & 793 \\
\rowcolor{subshade}
Dropped during task construction & $-127$ & $-57$ & $-184$ \\
Built sandbox tasks & 479 & 130 & 609 \\
\rowcolor{subshade}
Dropped in the final drawing check & $-8$ & $0$ & $-8$ \\
\midrule
\textbf{Verified task pool} & \textbf{471} & \textbf{130} & \textbf{601} \\
\rowcolor{subshade}
Private tasks & 371 & 30 & 401 \\
\midrule
\rowcolor{ourrow}
\textbf{\ours public benchmark} & \textbf{100} & \textbf{100} & \textbf{200} \\
\bottomrule
\end{tabular}%
}
\end{table}

\subsection{Task Subsets}

The $100$ public \ours-Recon tasks fall into three subsets.
\textbf{Standard Parts} covers $79$ industrial parts, whereas \textbf{Castings} covers $15$ multi-section castings modeled after textbook plates.
The remaining six \textbf{Revision} tasks ask the agent to modify a starting CAD script under an engineering change order while preserving its parametric relationships.
We normalize each Revision score against the starting solid so that an unchanged script scores zero, and the final judge re-executes the submitted script under perturbed driving parameters.

The $100$ public \ours-Design tasks fall into two subsets.
\textbf{Scratch Design} covers $57$ tasks that start from an empty envelope, where $m_{\text{ref}}$ is the mass of a verified reference part.
\textbf{Lightweighting} covers $43$ tasks that start from a provided baseline solid, where $m_{\text{ref}}$ is the mass of that baseline.
Every \ours-Design task record cites the exact clause of its source standard or rulebook that sets its loads and geometric bounds.
When a source leaves a value such as a fastener size or a deflection cap unspecified, the record flags the value that we supply as authored rather than sourced.
Appendix~\ref{sec:supp_workspace} walks through a representative task workspace and its final judge.

\section{Verifier Grading Details}
\label{sec:supp_metrics}

\subsection{Reconstruction Scores}

Both \ours-Recon scores compare the submitted solid with the reference B-rep at true scale, so neither of them rescales the submission before grading.

\paragraph{Mass score.}
For each positive scalar invariant $x$ with reference value $x_{\text{ref}}$, we score agreement using a log-ratio linear taper $\tau(x, x_{\text{ref}}; \delta_1, \delta_0) \in [0, 1]$ on $e = |\ln(x / x_{\text{ref}})|$ that gives full credit up to $\ln(1 + \delta_1)$ and zero credit beyond $\ln(1 + \delta_0)$.
By default $\delta_1 = 0.2\%$ and $\delta_0 = 10\%$, while a sheet rounding unit $\epsilon$ widens $\delta_1$ to $\max(0.002, A_{\text{ref}}\epsilon / V_{\text{ref}})$ on volume and inertia so that thin-walled parts are not penalized for printed rounding.
Volume and surface area use $s_V = \tau(V, V_{\text{ref}})$ and $s_A = \tau(A, A_{\text{ref}})$.
Center-of-mass offset uses a linear taper $s_c$ on $\|\mathbf{c} - \mathbf{c}_{\text{ref}}\|_2 / D_{\text{ref}}$ normalized by the reference bounding-box diagonal $D_{\text{ref}}$, and principal moments of inertia use $s_I = \frac{1}{2}\operatorname{mean}_k \tau_k + \frac{1}{2}\min_k \tau_k$ over the three sorted eigenvalues.
The mass score combines these four terms as
\begin{equation}
    S_{\text{mass}} = 0.40\, s_V + 0.25\, s_A + 0.20\, s_I + 0.15\, s_c.
    \label{eq:supp_smass}
\end{equation}

\paragraph{Mirrored parts.}
A mirrored part keeps the volume, area, and principal moments of the original, so the four mass terms alone cannot detect a reflection.
We therefore flag a part as chiral when its off-diagonal centroidal products of inertia exceed $10^{-4} \max_k I_k$ across a coordinate plane.
For a chiral part, the final judge also compares the submission with reflections of the reference across each chiral plane.
It caps $S_{\text{mass}}$ at $0.50$ whenever a reflected reference lies at least twice as close to the submission as the unreflected one, so a mirrored part cannot reach Solved.

\paragraph{Visual score.}
The final judge renders $512 \times 512$ binary masks of both solids inside a shared square window scaled to the reference diagonal, so that errors in scale or aspect ratio directly reduce overlap.
We compute boundary-tolerant intersection over union across the three principal orthographic views, an isometric view, and the section masks at every cutting plane drawn on the sheet.
To catch depth offsets on small features, we also compute a two-way surface alignment on fine triangulations at $0.01$~mm chord deflection, with full credit up to $0.50$~mm and zero credit beyond $1.25$~mm.
We combine all mask overlaps and the surface-alignment term as $\frac{1}{2}\operatorname{mean} + \frac{1}{2}\min$ to form $S_{\text{visual}}$, so that a missing section cut cannot be averaged away.

\subsection{Design Feasibility}
\label{sec:supp_fem}

Before meshing, the final judge checks that the submission is a single watertight B-rep solid that stays inside the allowed envelope, clears all keep-out zones, and leaves enough wall around each bolt and pin interface.
Solids that pass these geometric checks are meshed in Gmsh~\cite{geuzaine2009gmsh} with second-order 10-node tetrahedra and solved in CalculiX~\cite{dhondt2004calculix} as linear-elastic parts.
Point forces and single-node peak von Mises stress both diverge at sharp re-entrant corners as the mesh is refined, so the verifier avoids both of them.
Instead, it distributes interface loads over bearing faces and linearizes membrane-plus-bending stress across load-carrying sections, following ASME Section VIII Division 2~\cite{asme2023bpvc}.
When the source standard requires it, the final judge also runs a modal analysis for natural-frequency floors and a linear eigenvalue buckling analysis alongside the static stress and deflection limits.
A submission is \textbf{Feasible} only when every safety factor, deflection limit, frequency floor, and buckling threshold holds across all visible and held-out load cases.

\paragraph{Locating critical sections.}
Agents submit shapes that no task author can anticipate. Therefore, the verifier finds load-carrying sections on the submitted mesh rather than on predefined cutting planes.
For each load case, it visits surface nodes in order of decreasing raw von Mises stress and fits membrane-plus-bending stress on two section planes through each node.
It also reads lines through thin walls, along member roots, across notches, and at creases of the solid, all generated from the submitted geometry in the same way.
The search stops once the raw stress of the next node falls below the highest section stress found so far.
Points within $5$~mm of a support or a loaded interface are skipped because the boundary conditions create artificial stress peaks there.
Loaded pin bores are instead checked separately for net-section, shear-out, and bearing failure.
The safety factor of each load case is the yield strength divided by the highest section stress across all of these readings.

\subsection{Held-Out Load Cases}
\label{sec:supp_heldout}

To avoid tuning each task by hand, we generate every held-out load case of \ours-Design from a single rule template during task construction.
The template raises all visible loads by $10\%$, and it rotates or shifts the most direction-sensitive visible case while keeping its magnitude.
A few tasks also shift the load split between two mounting interfaces or perturb a pressure or thermal load.
Across the $100$ public tasks, the template produces $310$ held-out load cases, with a median of three per task.
The $10\%$ overload and the directional or positional shift each appear in $99$ tasks, whereas only seven tasks shift a load share and only two vary a pressure or thermal case.

During solvability verification, the reference part must pass every held-out case while already sitting near its target safety-factor band on the visible cases alone.
Held-out cases therefore test whether a design keeps enough margin, rather than hiding a new primary load from the agent.
We leave out pure sign reversals whenever the linear-elastic stress magnitudes are symmetric under load reversal, since such a case would repeat a visible one.
An independent reviewer also checks the governing cross-sections of each reference part by hand across all visible and held-out cases.
Every task brief tells the agent that the final judge evaluates unseen load perturbations without revealing their definitions, which mirrors how engineers keep margin beyond the nominal loads.

\subsection{Verifier Validation}

We validate both the FEM solver and the scoring rules before using them to grade agents.
With second-order tetrahedra, our Gmsh and CalculiX pipeline reproduces the NAFEMS benchmarks LE1, LE10, and LE11 within $1.5\%$ of their analytical reference values.
It also matches the published $35{,}568$-node von Mises stress field of SimJEB~\cite{whalen2021simjeb} bracket $148$ with a Pearson correlation of $r = 0.988$.
Trivial submissions cannot score well either, because empty or no-op scripts score at most $0.006$ on \ours-Recon and $0.000$ on \ours-Design.
Boxes that fill the reference extent reach at most $0.479$, and none of $459$ injected dimension misreads and geometric counterexamples reaches the $0.95$ threshold.

\section{Evaluation Setup and Efficiency Metrics}
\label{sec:supp_eval}

\subsection{Sandbox and Final Judge}

Every agent session runs inside an isolated Linux container~\cite{harbor2026} orchestrated by Harbor~0.22.0 with two vCPUs, $8$~GB of memory, and $16$~GB of disk.
The wall-clock budget is one hour on \ours-Recon and two hours on \ours-Design.
Agents are told not to use external network resources, and an egress filter blocks internet access outside the system package mirrors.
Every container provides Python CAD kernels~\cite{build123d,cadquery} built on OpenCASCADE, together with Matplotlib, VTK, and Pillow for rendering.
\ours-Design containers also install Gmsh~\cite{geuzaine2009gmsh}, CalculiX~\cite{dhondt2004calculix}, and the in-loop checker.

After the session ends, the final judge grades the submission in a separate container with all network interfaces disabled.
This container has two vCPUs with $8$~GB of memory and a $30$-minute limit on \ours-Recon, and two vCPUs with $32$~GB of memory and a four-hour limit on \ours-Design.
Submitted scripts execute in an isolated child process that exports only a STEP solid for OpenCASCADE verification.
A static abstract syntax tree scan across $5{,}775$ submitted scripts and a post-hoc audit of filesystem search commands in evaluated trajectories found zero reference leaks and zero score changes under clean STEP replay.

\subsection{Agent Harnesses}

We evaluate each proprietary model inside its provider's native command-line harness and each open-weight model inside Terminus-2~\cite{merrill2026terminalbench}, details are listed in Table~\ref{tab:eval_details}.
Sampling parameters remain at vendor defaults across all harnesses.
On Terminus-2, proactive history summarization triggers when estimated free context drops below $8{,}000$ tokens, and rolling image caps prevent provider payload refusals during long cropping loops.

\begin{table*}[t]
\centering
\caption{\textbf{Evaluation settings and agent harness configurations.} $^{\dagger}$Text-only model evaluated on \ours-Design only.}
\label{tab:eval_details}
\small
\setlength{\tabcolsep}{7.2pt}
\renewcommand{\arraystretch}{1.15}
\resizebox{\textwidth}{!}{%
\begin{tabular}{@{}l l l l r r@{}}
\toprule
\rowcolor{headshade}
\textbf{Model} & \textbf{Agent Harness} & \textbf{Vision Input} & \textbf{Reasoning Configuration} & \textbf{Context} & \textbf{Max Out / Call} \\
\midrule
\googlelogo Gemini 4 Argon & Antigravity CLI 1.4.2 & Native multimodal & Default thinking & 1,048k & 65,536 \\
\googlelogo Gemini 3.8 Flash & Antigravity CLI 1.4.2 & Native multimodal & Default thinking & 1,048k & 65,536 \\
\midrule
\openailogo GPT-6.1 Sol & Codex CLI 0.166.0 & Native multimodal & Medium reasoning effort & 258k & Provider default \\
\openailogo GPT-6.1 Terra & Codex CLI 0.166.0 & Native multimodal & Medium reasoning effort & 475k & Provider default \\
\midrule
\anthropiclogo Claude Opus 5.5 & Claude Code 2.1 & Native multimodal & Medium adaptive thinking & 1,000k & 128,000 \\
\anthropiclogo Claude Sonnet 5.5 & Claude Code 2.1 & Native multimodal & Medium adaptive thinking & 1,000k & 128,000 \\
\anthropiclogo Claude Haiku 4.5 & Claude Code 2.1 & Native multimodal & Extended thinking, 32k budget & 200k & 32,000 \\
\midrule
\deepseeklogo DeepSeek V4.1 Flash & Terminus-2 & Image tool, up to 20 & Thinking enabled & 100k & Provider default \\
\qwenlogo Qwen3.8-27B & Terminus-2 & Image tool, up to 30 & Default thinking & 100k & Provider default \\
\zailogo GLM-5.3-Flash & Terminus-2 & Image tool, up to 30 & Default thinking & 100k & Provider default \\
\deepseeklogo DeepSeek V4-Pro$^{\dagger}$ & Terminus-2 & Text-only & Thinking enabled & 100k & Provider default \\
\bottomrule
\end{tabular}%
}
\end{table*}

\subsection{Model Efficiency and Token Usage}

Table~\ref{tab:efficiency} reports per-task mean agent steps, input tokens, and generated output tokens including internal reasoning across both tracks.
Internal reasoning accounts for roughly $60\%$ to $70\%$ of generated output tokens on Gemini~4 Argon, Gemini~3.8 Flash, GPT-6.1 Sol, Claude Opus~5.5, and Claude Sonnet~5.5.
On native proprietary harnesses, \ours-Design consumes four to fifteen times more agent steps and input tokens than \ours-Recon because agents iterate repeatedly against the in-loop FEM solver.
Across all models, prompt caching serves $78.7\%$ to $98.8\%$ of total input tokens over these multi-turn trajectories.

\begin{table*}[t]
\centering
\caption{\textbf{Per-task mean agent steps and token usage.} \textbf{In (M)} reports input tokens in millions and \textbf{Out (k)} reports output tokens in thousands including internal reasoning. $^{\dagger}$Text-only model evaluated on \ours-Design only.}
\label{tab:efficiency}
\small
\setlength{\tabcolsep}{9.8pt}
\renewcommand{\arraystretch}{1.15}
\resizebox{\textwidth}{!}{%
\begin{tabular}{@{}l rrr rrr rrr@{}}
\toprule
\rowcolor{headshade}
 & \multicolumn{3}{c}{\textbf{\ours-Recon}} & \multicolumn{3}{c}{\textbf{\ours-Design}} & \multicolumn{3}{c}{\textbf{Overall}} \\
\cmidrule(lr){2-4} \cmidrule(lr){5-7} \cmidrule(l){8-10}
\rowcolor{headshade}
\textbf{Model} & \textbf{Steps} & \textbf{In (M)} & \textbf{Out (k)} & \textbf{Steps} & \textbf{In (M)} & \textbf{Out (k)} & \textbf{Steps} & \textbf{In (M)} & \textbf{Out (k)} \\
\midrule
\googlelogo Gemini 4 Argon & 43.7 & 4.39 & 79.3 & 103.8 & 21.71 & 196.6 & 73.7 & 13.05 & 138.0 \\
\googlelogo Gemini 3.8 Flash & 195.8 & 20.30 & 128.6 & 148.3 & 15.93 & 137.7 & 172.0 & 18.12 & 133.1 \\
\midrule
\openailogo GPT-6.1 Sol & 16.2 & 0.59 & 10.1 & 127.4 & 10.51 & 59.4 & 71.8 & 5.55 & 34.7 \\
\openailogo GPT-6.1 Terra & 11.2 & 0.24 & 4.3 & 177.3 & 10.19 & 19.4 & 94.2 & 5.22 & 11.9 \\
\midrule
\anthropiclogo Claude Opus 5.5 & 10.4 & 0.42 & 17.9 & 40.6 & 3.19 & 44.8 & 25.5 & 1.81 & 31.3 \\
\anthropiclogo Claude Sonnet 5.5 & 4.2 & 0.09 & 5.1 & 33.6 & 2.38 & 37.4 & 18.9 & 1.24 & 21.3 \\
\anthropiclogo Claude Haiku 4.5 & 29.6 & 1.11 & 17.9 & 74.0 & 4.69 & 34.4 & 51.8 & 2.90 & 26.2 \\
\midrule
\deepseeklogo DeepSeek V4.1 Flash & 73.7 & 3.14 & 414.4 & 163.5 & 8.19 & 251.7 & 118.6 & 5.66 & 333.0 \\
\qwenlogo Qwen3.8-27B & 34.1 & 1.31 & 111.6 & 68.2 & 3.24 & 197.7 & 51.2 & 2.28 & 154.6 \\
\zailogo GLM-5.3-Flash & 98.7 & 10.30 & 126.2 & 305.7 & 14.73 & 190.2 & 202.2 & 12.51 & 158.2 \\
\deepseeklogo DeepSeek V4-Pro$^{\dagger}$ & --- & --- & --- & 182.3 & 9.13 & 224.4 & --- & --- & --- \\
\bottomrule
\end{tabular}%
}
\end{table*}

\section{Additional Results}
\label{sec:supp_results}

\subsection{Results by Task Subset}

Table~\ref{tab:subsets} breaks down the results of each model by task subset, where Standard groups Standard Parts and Revision into $85$ tasks because both come from industrial components.
Castings are by far the hardest \ours-Recon subset, as Gemini~4 Argon solves $93.3\%$ of them while every other model stays at or below $20.0\%$.
On \ours-Design, Gemini~4 Argon, GPT-6.1 Sol, and Claude Opus~5.5 all score higher on Lightweighting than on Scratch Design.

\begin{table}[h]
\centering
\caption{\textbf{Solved and Feasible rates by task subset (\%).} $^{\dagger}$Text-only model, evaluated on \ours-Design only.}
\label{tab:subsets}
\small
\setlength{\tabcolsep}{4pt}
\renewcommand{\arraystretch}{1.15}
\resizebox{\linewidth}{!}{%
\begin{tabular}{@{}l cc cc@{}}
\toprule
\rowcolor{headshade}
 & \multicolumn{2}{c}{\cellcolor{headshade}\textbf{\ours-Recon, Solved}} & \multicolumn{2}{c}{\cellcolor{headshade}\textbf{\ours-Design, Feasible}} \\
\cmidrule(lr){2-3} \cmidrule(lr){4-5}
\rowcolor{headshade}
\multirow{-2}{*}{\textbf{Model}} & \textbf{Standard} & \textbf{Castings} & \textbf{Scratch Design} & \textbf{Lightweighting} \\
\midrule
\googlelogo Gemini 4 Argon & \textbf{88.2} & \textbf{93.3} & 50.9 & \textbf{74.4} \\
\rowcolor{subshade}
\googlelogo Gemini 3.8 Flash & 54.1 & 6.7 & 59.6 & 48.8 \\
\openailogo GPT-6.1 Sol & \underline{85.9} & \underline{20.0} & \textbf{68.4} & \underline{72.1} \\
\rowcolor{subshade}
\openailogo GPT-6.1 Terra & 72.9 & 0.0 & \underline{64.9} & 58.1 \\
\anthropiclogo Claude Opus 5.5 & 74.1 & 13.3 & 54.4 & 69.8 \\
\rowcolor{subshade}
\anthropiclogo Claude Sonnet 5.5 & 35.3 & 0.0 & 15.8 & 32.6 \\
\anthropiclogo Claude Haiku 4.5 & 1.2 & 0.0 & 0.0 & 0.0 \\
\rowcolor{subshade}
\deepseeklogo DeepSeek V4.1 Flash & 23.5 & 0.0 & 52.6 & 41.9 \\
\qwenlogo Qwen3.8-27B & 7.1 & 0.0 & 17.5 & 25.6 \\
\rowcolor{subshade}
\zailogo GLM-5.3-Flash & 12.9 & 0.0 & 8.8 & 14.0 \\
\deepseeklogo DeepSeek V4-Pro$^{\dagger}$ & --- & --- & 21.1 & 20.9 \\
\bottomrule
\end{tabular}%
}
\end{table}

\subsection{Effect of Held-Out Load Cases}

Table~\ref{tab:heldout_effect} compares the Feasible rate at the final judge with the Feasible rate on visible load cases alone.
It also reports the share of failed submissions that pass every visible check and fail only on held-out cases.
On visible cases alone, GPT-6.1 Sol would reach $98.0\%$ Feasible and all five strongest agents would exceed $79.0\%$, which crowds the leaderboard near its ceiling.
The held-out cases preserve the model ranking while bringing the top score down to $70.0\%$.
For GPT-6.1 Sol, $93.3\%$ of failures pass every visible check yet lack margin on held-out cases, whereas weaker models below $25.0\%$ Feasible already fail visible requirements.

\begin{table}[h]
\centering
\caption{\textbf{Feasible rate on \ours-Design with and without the held-out load cases.}}
\label{tab:heldout_effect}
\small
\setlength{\tabcolsep}{3.5pt}
\renewcommand{\arraystretch}{1.14}
\resizebox{\linewidth}{!}{%
\begin{tabular}{@{}lccc@{}}
\toprule
\rowcolor{headshade}
\textbf{Model} & \textbf{Visible (\%)} & \textbf{Offline (\%)} & \textbf{Held-out only (\%)} \\
\midrule
\openailogo GPT-6.1 Sol & 98.0 & 70.0 & 93.3 \\
\rowcolor{subshade}
\openailogo GPT-6.1 Terra & 91.0 & 62.0 & 76.3 \\
\anthropiclogo Claude Opus 5.5 & 86.0 & 61.0 & 64.1 \\
\rowcolor{subshade}
\googlelogo Gemini 4 Argon & 84.0 & 61.0 & 59.0 \\
\googlelogo Gemini 3.8 Flash & 79.0 & 55.0 & 53.3 \\
\rowcolor{subshade}
\deepseeklogo DeepSeek V4.1 Flash & 64.0 & 48.0 & 30.8 \\
\anthropiclogo Claude Sonnet 5.5 & 51.0 & 23.0 & 36.4 \\
\rowcolor{subshade}
\deepseeklogo DeepSeek V4-Pro & 28.0 & 21.0 & 8.9 \\
\qwenlogo Qwen3.8-27B & 26.0 & 21.0 & 6.3 \\
\rowcolor{subshade}
\zailogo GLM-5.3-Flash & 16.0 & 11.0 & 5.6 \\
\anthropiclogo Claude Haiku 4.5 & 0.0 & 0.0 & 0.0 \\
\bottomrule
\end{tabular}%
}
\end{table}

\subsection{Sensitivity to the Solved Threshold}

Table~\ref{tab:tau_sensitivity} varies the threshold $\tau$ that both $S_{\text{mass}}$ and $S_{\text{visual}}$ must reach from $0.90$ to $0.995$ for all $10$ multimodal models on \ours-Recon.
The model ranking stays identical at every threshold with Spearman $\rho = 1.00$, confirming that our conclusions do not depend on the default of $0.95$.
Raising $\tau$ from $0.95$ to $0.995$ lowers the Solved rate by $3.0$ points for Gemini~4 Argon and by $7.0$ to $11.0$ points for GPT-6.1 Sol and Claude Opus~5.5.

\begin{table}[h]
\centering
\caption{\textbf{\ours-Recon solved rate (\%) across per-rubric thresholds $\tau$.} Our default threshold of $\tau = 0.95$ is shaded.}
\label{tab:tau_sensitivity}
\small
\setlength{\tabcolsep}{3.5pt}
\renewcommand{\arraystretch}{1.14}
\resizebox{\linewidth}{!}{%
\begin{tabular}{@{}lc>{\columncolor{subshade}}cccc@{}}
\toprule
\rowcolor{headshade}
\textbf{Model} & $\tau=0.90$ & $\tau=0.95$ & $\tau=0.98$ & $\tau=0.99$ & $\tau=0.995$ \\
\midrule
\googlelogo Gemini 4 Argon & 90.0 & 89.0 & 88.0 & 88.0 & 86.0 \\
\openailogo GPT-6.1 Sol & 82.0 & 76.0 & 73.0 & 71.0 & 69.0 \\
\anthropiclogo Claude Opus 5.5 & 71.0 & 65.0 & 60.0 & 58.0 & 54.0 \\
\openailogo GPT-6.1 Terra & 66.0 & 62.0 & 58.0 & 54.0 & 53.0 \\
\googlelogo Gemini 3.8 Flash & 50.0 & 47.0 & 43.0 & 40.0 & 39.0 \\
\anthropiclogo Claude Sonnet 5.5 & 35.0 & 30.0 & 28.0 & 25.0 & 24.0 \\
\deepseeklogo DeepSeek V4.1 Flash & 20.0 & 20.0 & 20.0 & 18.0 & 18.0 \\
\zailogo GLM-5.3-Flash & 11.0 & 11.0 & 10.0 & 10.0 & 10.0 \\
\qwenlogo Qwen3.8-27B & 7.0 & 6.0 & 6.0 & 6.0 & 6.0 \\
\anthropiclogo Claude Haiku 4.5 & 1.0 & 1.0 & 1.0 & 1.0 & 1.0 \\
\bottomrule
\end{tabular}%
}
\end{table}

\subsection{Pose Alignment of Failed Reconstructions}
\label{sec:supp_pose}

A failed reconstruction could in principle contain the correct shape in a rotated or mirrored coordinate frame.
To test this, we score every failed submission on the verified pool again under the best rigid or mirrored alignment over all $48$ axis permutations.
This alignment recovers only $6.9\%$ of failed runs, confirming that more than $93\%$ of failures are genuine shape errors rather than pose errors.
Manual inspection shows that the most common error attaches a dimension to the wrong feature, accounting for $46\%$ to $64\%$ of failures across models.

\section{Behavior Analysis Details}
\label{sec:supp_behavior}

\subsection{Classifying Agent Actions and Per-Model Breakdown}

Tables~\ref{tab:behavior_recon} and~\ref{tab:behavior_design} report the per-model behavior statistics on \ours-Recon and \ours-Design behind Figures~\ref{fig:workflow} and~\ref{fig:failure}.
We classify generated images automatically from the tool-call trace, counting crops when a script slices the input drawing and renders when it builds or loads a CAD solid.
The four workflow stages follow the same trace.
Opening workspace files or viewing full or cropped drawings counts as input reading, whereas editing or executing CAD scripts counts as writing CAD code.
Invoking or awaiting the in-loop FEM verifier and reading its output counts as FEM checks, and rendering or viewing the built solid counts as render inspection.
The time between two actions is charged to the earlier action, and pure wait calls inherit the stage that they wait on.
On a random sample of $252$ actions, these rules agree in $90\%$ of cases with an independent language-model annotator that did not see the rule labels.

\begin{table*}[t]
\centering
\caption{\textbf{Per-model behavior breakdown on \ours-Recon.} Columns report median task duration, mean time share per workflow stage, visual self-verification rates, and Solved rates across drawing dimension tiers.}
\label{tab:behavior_recon}
\small
\setlength{\tabcolsep}{5.2pt}
\renewcommand{\arraystretch}{1.15}
\resizebox{\textwidth}{!}{%
\begin{tabular}{@{}l r rrr rrrr rrr@{}}
\toprule
\rowcolor{headshade}
 & \textbf{Med.} & \multicolumn{3}{c}{\textbf{Workflow Stage Share (\%)}} & \multicolumn{4}{c}{\textbf{Visual Self-Verification}} & \multicolumn{3}{c}{\textbf{Solved by Dimensions (\%)}} \\
\cmidrule(lr){3-5} \cmidrule(lr){6-9} \cmidrule(l){10-12}
\rowcolor{headshade}
\textbf{Model} & \textbf{Time (m)} & \textbf{Read} & \textbf{CAD} & \textbf{Render} & \textbf{Crops (\%)} & \textbf{Med.\ Crops} & \textbf{Renders (\%)} & \textbf{Med.\ Rend.} & $<27$ & $27$--$49$ & $\ge 50$ \\
\midrule
\googlelogo Gemini 4 Argon & 20.8 & 54.6 & 38.7 & 6.7 & 96.8 & 10.5 & 70.2 & 1.5 & 96.6 & 93.5 & 77.4 \\
\googlelogo Gemini 3.8 Flash & 36.2 & 62.6 & 35.7 & 1.7 & 100.0 & 44.0 & 25.5 & 0.0 & 75.9 & 58.1 & 3.2 \\
\midrule
\openailogo GPT-6.1 Sol & 3.2 & 43.6 & 44.1 & 12.3 & 74.5 & 4.5 & 66.0 & 1.5 & 96.6 & 100.0 & 32.3 \\
\openailogo GPT-6.1 Terra & 1.6 & 42.5 & 55.0 & 2.5 & 44.7 & 0.0 & 10.6 & 0.0 & 93.1 & 83.9 & 12.9 \\
\midrule
\anthropiclogo Claude Opus 5.5 & 2.8 & 54.0 & 41.4 & 4.6 & 61.7 & 3.0 & 48.9 & 0.0 & 93.1 & 71.0 & 29.0 \\
\anthropiclogo Claude Sonnet 5.5 & 0.8 & 53.2 & 46.8 & 0.0 & 1.1 & 0.0 & 0.0 & 0.0 & 65.5 & 16.1 & 0.0 \\
\anthropiclogo Claude Haiku 4.5 & 3.3 & 11.3 & 87.6 & 1.1 & 0.0 & 0.0 & 0.0 & 0.0 & 0.0 & 0.0 & 0.0 \\
\midrule
\deepseeklogo DeepSeek V4.1 Flash & 60.0 & 89.1 & 10.9 & 0.1 & 98.9 & 51.0 & 0.0 & 0.0 & 41.4 & 6.5 & 0.0 \\
\qwenlogo Qwen3.8-27B & 60.0 & 73.8 & 24.4 & 1.8 & 90.4 & 15.5 & 12.8 & 0.0 & 6.9 & 0.0 & 0.0 \\
\zailogo GLM-5.3-Flash & 60.0 & 80.3 & 19.4 & 0.3 & 100.0 & 78.5 & 9.6 & 0.0 & 20.7 & 0.0 & 0.0 \\
\bottomrule
\end{tabular}%
}
\end{table*}

\begin{table*}[t]
\centering
\caption{\textbf{Per-model behavior breakdown on \ours-Design.} Columns report mean time share per workflow stage, in-loop FEM verifier usage after the final edit, and pass rates on visible checks versus the final judge.}
\label{tab:behavior_design}
\small
\setlength{\tabcolsep}{12.4pt}
\renewcommand{\arraystretch}{1.15}
\resizebox{\textwidth}{!}{%
\begin{tabular}{@{}l rrrr rr rr@{}}
\toprule
\rowcolor{headshade}
 & \multicolumn{4}{c}{\textbf{Workflow Stage Share (\%)}} & \multicolumn{2}{c}{\textbf{In-Loop Check}} & \multicolumn{2}{c}{\textbf{Submission Outcome (\%)}} \\
\cmidrule(lr){2-5} \cmidrule(lr){6-7} \cmidrule(l){8-9}
\rowcolor{headshade}
\textbf{Model} & \textbf{Read} & \textbf{CAD} & \textbf{FEM} & \textbf{Render} & \textbf{Med.\ \#} & \textbf{Verified (\%)} & \textbf{Vis.\ Pass} & \textbf{Feasible} \\
\midrule
\googlelogo Gemini 4 Argon & 12.3 & 26.2 & 61.3 & 0.2 & 10 & 96.0 & 84.0 & 61.0 \\
\googlelogo Gemini 3.8 Flash & 15.0 & 20.3 & 64.7 & 0.0 & 8 & 92.0 & 79.0 & 55.0 \\
\midrule
\openailogo GPT-6.1 Sol & 2.7 & 10.9 & 84.6 & 1.8 & 16 & 99.0 & 98.0 & 70.0 \\
\openailogo GPT-6.1 Terra & 1.9 & 4.8 & 93.3 & 0.0 & 10 & 100.0 & 91.0 & 62.0 \\
\midrule
\anthropiclogo Claude Opus 5.5 & 2.3 & 13.9 & 83.5 & 0.2 & 6 & 99.0 & 86.0 & 61.0 \\
\anthropiclogo Claude Sonnet 5.5 & 4.0 & 14.8 & 81.1 & 0.0 & 8 & 89.0 & 51.0 & 23.0 \\
\anthropiclogo Claude Haiku 4.5 & 2.0 & 49.7 & 48.3 & 0.0 & 26 & 83.0 & 0.0 & 0.0 \\
\midrule
\deepseeklogo DeepSeek V4.1 Flash & 15.2 & 14.8 & 69.9 & 0.1 & 19 & 96.0 & 64.0 & 48.0 \\
\qwenlogo Qwen3.8-27B & 27.1 & 39.6 & 32.8 & 0.4 & 5 & 62.0 & 26.0 & 21.0 \\
\zailogo GLM-5.3-Flash & 16.8 & 30.2 & 52.3 & 0.6 & 26 & 73.0 & 16.0 & 11.0 \\
\deepseeklogo DeepSeek V4-Pro & 14.0 & 20.4 & 65.6 & 0.0 & 18 & 87.0 & 28.0 & 21.0 \\
\bottomrule
\end{tabular}%
}
\end{table*}

\subsection{Time Use}

\paragraph{Most agents submit early on \ours-Recon.}
As shown in Table~\ref{tab:behavior_recon}, Claude and GPT agents submit after a median of $0.8$ to $3.3$ minutes, leaving most of the one-hour \ours-Recon budget unused.
On \ours-Design, the same agents iterate far longer against the in-loop verifier at $30.8$ to $85.9$ median minutes, so \ours-Design accounts for the vast majority of total runtime.
The three multimodal open-weight agents are the exception on \ours-Recon because they keep cropping the drawing until the $60$-minute limit and rarely render a valid solid.

\begin{figure*}[t]
    \centering
    \includegraphics[width=\textwidth]{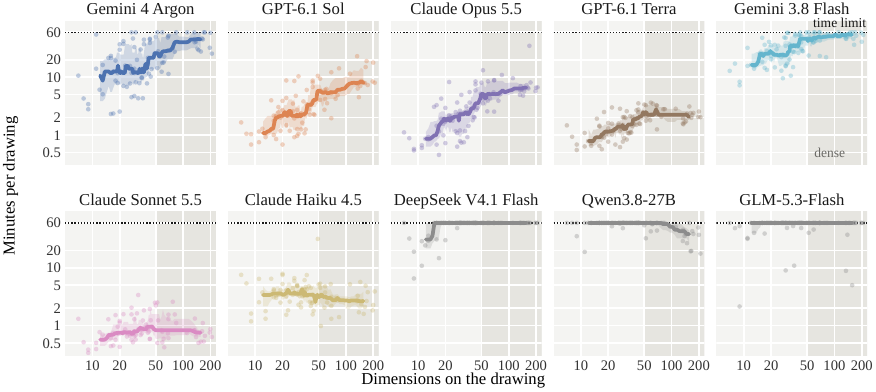}
    \caption{\textbf{Time per \ours-Recon drawing against its dimension count.} Each dot represents one drawing, the curve shows a running median with its interquartile band, and the shaded region marks dense drawings with at least $50$ dimensions.}
    \label{fig:effort}
\end{figure*}

\paragraph{Strong agents spend more time on denser drawings.}
Figure~\ref{fig:effort} plots the time that each agent spends on every \ours-Recon drawing against its dimension count.
Gemini~4 Argon, GPT-6.1 Sol, and Claude Opus~5.5 spend three to five times longer on dense drawings than on sparse ones, with Gemini~4 Argon reaching a median of $40.4$ minutes on dense sheets.
Claude Sonnet~5.5 and Claude Haiku~4.5 spend roughly the same short duration regardless of density, whereas open-weight agents exhaust nearly the full hour across all tiers.

\subsection{Verification Before Submission}

We count a \ours-Design run as verified at submission when the in-loop FEM verifier executes after the last edit of the CAD script.
As reported in Table~\ref{tab:behavior_design}, this holds in $96.0\%$ to $100.0\%$ of runs for Gemini~4 Argon, GPT-6.1 Sol, GPT-6.1 Terra, Claude Opus~5.5, and DeepSeek V4.1 Flash, and in $92.0\%$ for Gemini~3.8 Flash.
It drops to $73.0\%$ for GLM-5.3-Flash and $62.0\%$ for Qwen3.8-27B, showing that weaker open-weight agents frequently submit designs without checking their final edit.
This shows that frontier LLMs perform extensive verification on their own submission, showing initial signs of failure identification and attribution at test time~\citep{whoandwhenpro2026,zhang2025which,liu2026learning,liu2025divide}.

\subsection{Visible Safety Margins}
\label{sec:supp_margin}

\begin{figure}[h]
    \centering
    \includegraphics[width=\linewidth]{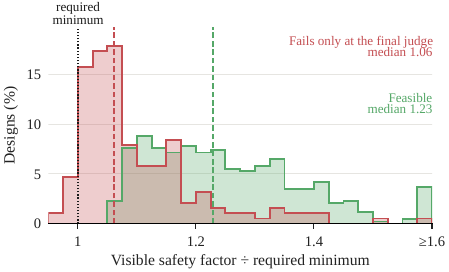}
    \caption{\textbf{Visible safety-factor ratio of \ours-Design submissions}, pooled across evaluated models.}
    \label{fig:margin}
\end{figure}

Because the in-loop verifier evaluates only the visible load cases, strong agents tend to trim material until those checks barely pass.
Figure~\ref{fig:margin} compares the lowest visible safety factor divided by the required floor between feasible designs and designs that fail only at the final judge.
Pooled across all agents, designs that fail only at the final judge sit at a median ratio of $1.06$, compared with $1.23$ for feasible designs.
Under linear-elastic analysis, a ratio of $1.06$ leaves only $6\%$ load reserve before violating a visible case, whereas feasible parts retain a $23\%$ reserve that absorbs $10\%$ overloads and directional shifts.

\begin{figure*}[t]
    \centering
    \includegraphics[width=\textwidth]{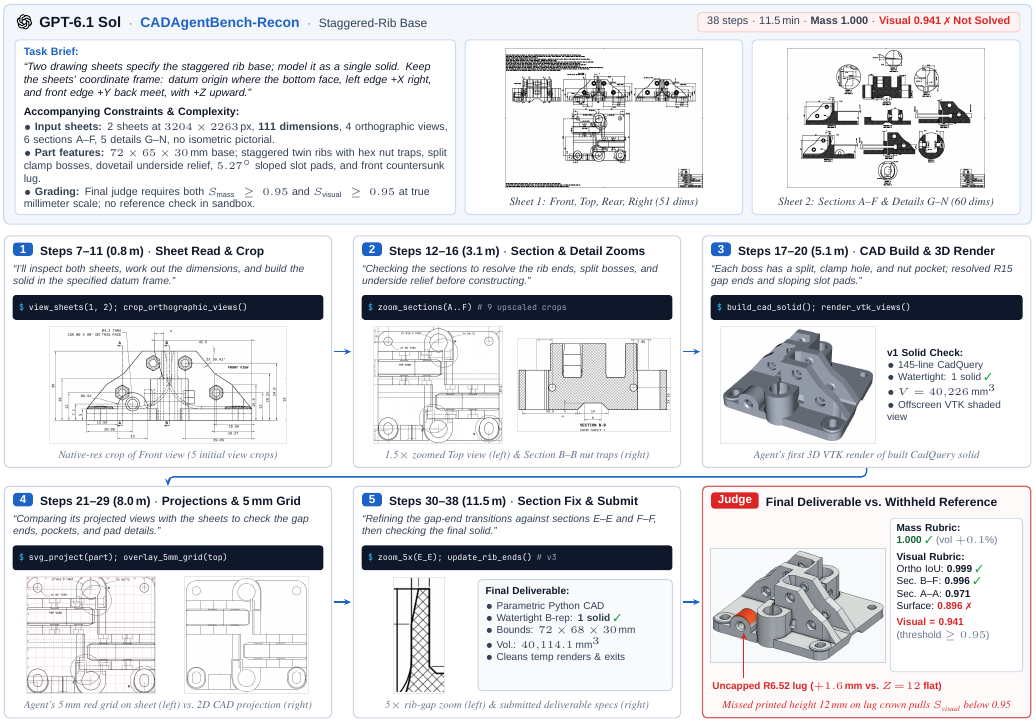}
    \caption{\textbf{Case Study 1: sequential trace of GPT-6.1 Sol on \ours-Recon.} The agent crops views, checks 3D renders and 2D projections, and matches mass properties at $S_{\text{mass}} = 1.000$, while missing a $1.6$~mm flat truncation on the front lug that lowers $S_{\text{visual}}$ to $0.941$.}
    \label{fig:case_recon}
\end{figure*}

\begin{figure*}[t]
    \centering
    \includegraphics[width=\textwidth]{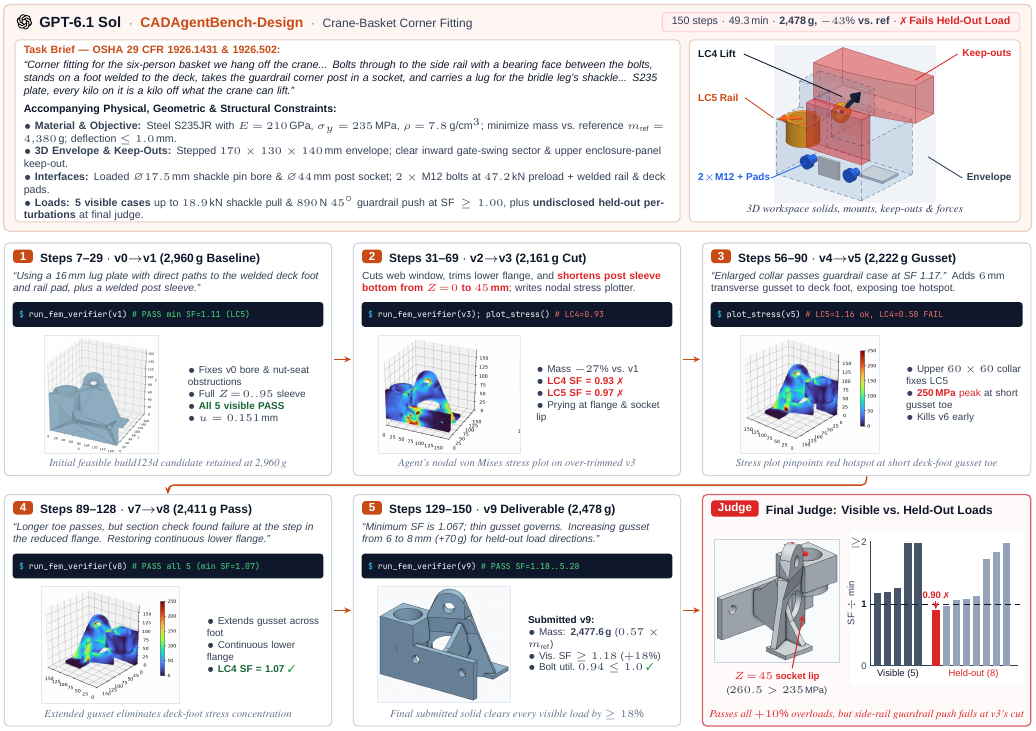}
    \caption{\textbf{Case Study 2: sequential trace of GPT-6.1 Sol on \ours-Design.} Across nine revisions, the agent cuts mass by $43\%$ and clears every visible case and $+10\%$ overload, yet fails an off-axis held-out guardrail load at a shortened post socket.}
    \label{fig:case_design}
\end{figure*}

\subsection{Case Studies of Agent Trajectories}
\label{sec:supp_cases}

To illustrate how frontier agents work and where subtle failures arise, Figures~\ref{fig:case_recon} and~\ref{fig:case_design} trace two single-task episodes of GPT-6.1 Sol from task reading to final-judge grading.

\paragraph{Case Study 1: Multi-view reconstruction.}
Figure~\ref{fig:case_recon} follows GPT-6.1 Sol across $38$ steps on a two-sheet staggered-rib base with $111$ printed dimensions, six section views, and five detail views.
Because full-sheet viewing downscales fine callouts, the agent crops native-resolution orthographic and section views, builds a parametric CadQuery solid, and renders shaded 3D views via VTK.
It then projects 2D orthographic views from its own solid, overlays a calibrated $5$~mm coordinate grid onto the input sheet to verify feature locations, and zooms into Section~E--E to refine an internal rib-gap transition.
The submitted solid reaches $S_{\text{mass}} = 1.000$ and exceeds $0.996$ IoU across all orthographic views and five of six sections.
However, the agent leaves the front countersunk lug as a full $R6.52$ arc instead of truncating its crown flat at the printed $12$~mm height, which lowers surface alignment to $0.896$ and pulls $S_{\text{visual}}$ down to $0.941$, just below the $0.95$ threshold.

\paragraph{Case Study 2: Iterative structural optimization.}
Figure~\ref{fig:case_design} traces GPT-6.1 Sol across $150$ steps on a welded steel crane-basket corner fitting governed by OSHA~29~CFR~1926.1431 and~1926.502.
Starting from an initial feasible candidate at $2{,}960$~g, the agent writes a nodal von Mises stress plotter and iterates through nine candidates against the in-loop FEM verifier.
During lightweighting, it cuts a web window and shortens the guardrail post socket bottom from $Z = 0$ to $Z = 45$~mm, which triggers visible bending failures.
Using its stress plots, it adds an upper collar, extends a short deck-foot gusset, restores a continuous lower rail flange, and thickens the governing gusset from $6$~mm to $8$~mm at $2{,}478$~g to add reserve for held-out loads.
At the final judge, that thickened gusset carries all five $+10\%$ held-out overloads, yet rotating the $890$~N guardrail push perpendicular to the side rail raises bending across the shortened socket lip to $260.5$~MPa and drops its safety factor to $0.90$.

\section{Example of Task Workspace}
\label{sec:supp_workspace}

\begin{figure*}[p]
    \centering
    \includegraphics[width=\textwidth]{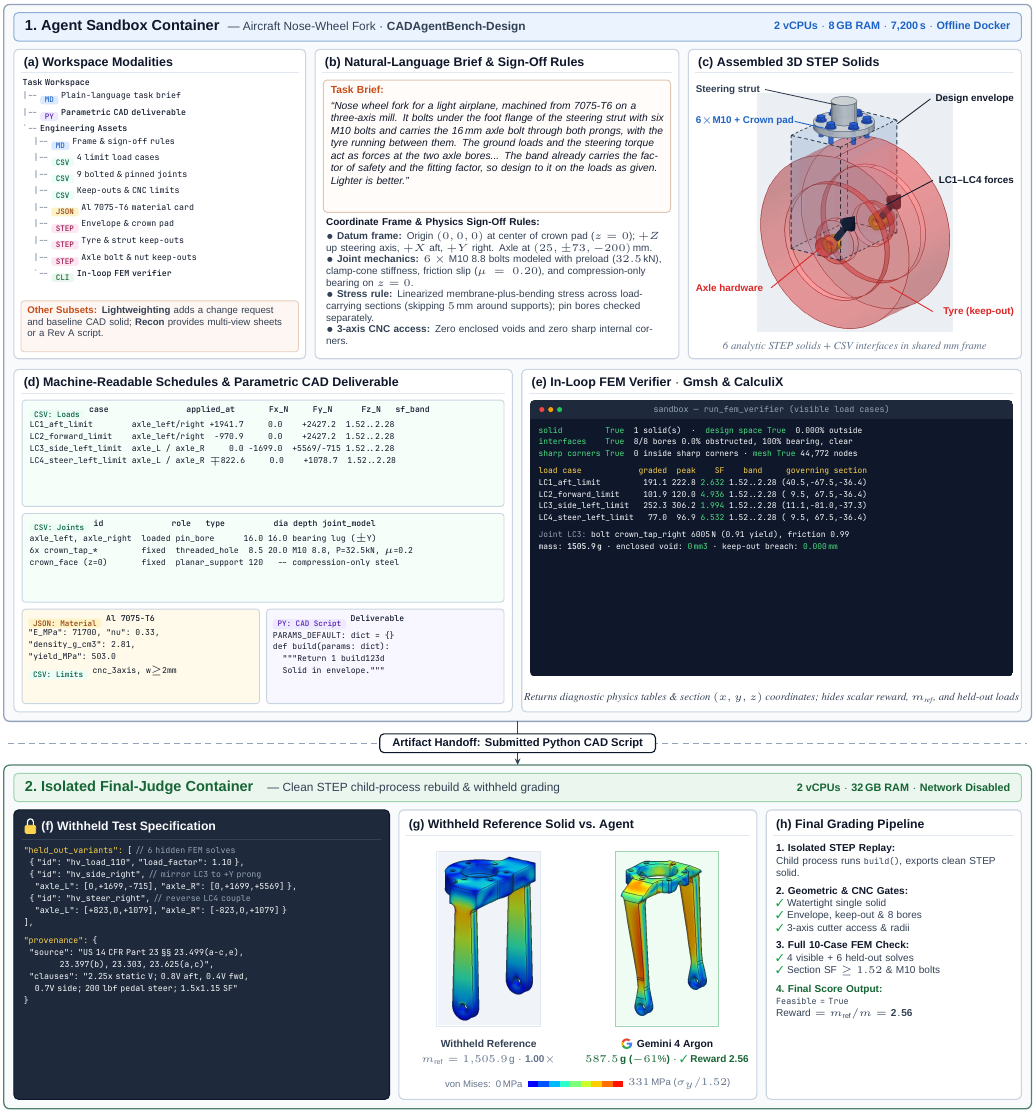}
    \caption{\textbf{An example of the workspace and final-judge on a \ours-Design nose-wheel fork task.}
    The agent sandbox provides a plain-language brief, structured load and joint schedules, a material card, six analytic STEP solids, and the in-loop FEM verifier, while an isolated final-judge container rebuilds the submitted CAD script against withheld load cases and the reference solid.}
    \label{fig:workspace}
\end{figure*}

Figure~\ref{fig:workspace} walks through a representative task on \ours-Design to illustrate how engineering specifications and physics verification are organzied and provided to the LLM agent.

\paragraph{Agent sandbox.}
As shown in Figure~\ref{fig:workspace}a--d, each \ours-Design workspace combines a plain-language brief, coordinate-frame and physics sign-off rules, and a parametric Python CAD template.
Alongside these documents, structured CSV and JSON schedules specify limit loads, bolted and pinned interfaces, keep-out zones, manufacturing limits, and material properties, paired with exact STEP B-rep solids for the design envelope, contact pads, and keep-outs.
In this nose-wheel fork task, six STEP solids define the $110\times 180\times 222$~mm envelope, the compression-only steering-strut flange on $z = 0$, and four keep-out volumes including the spinning tyre between the two axle bores and the six M10 crown bolts.
Lightweighting tasks add an engineering change request and a starting baseline solid, whereas \ours-Recon tasks provide high-resolution multi-view drawing sheets or a starting parametric script on Revision tasks.

\paragraph{In-loop verification.}
During iteration, agents invoke the in-loop FEM verifier as shown in Figure~\ref{fig:workspace}e, which meshes the candidate solid in Gmsh and solves every visible load case in CalculiX.
Rather than returning a scalar reward that could leak reference targets, the verifier prints physical diagnostics covering geometric and 3-axis CNC access gates, bore engagement, linearized section stresses with their 3D coordinates, and bolt utilizations.

\paragraph{Final judge.}
After the episode ends, only the submitted CAD script crosses into the isolated final-judge container shown in Figure~\ref{fig:workspace}f--h.
The withheld test specification records the US~14~CFR~Part~23 clause provenance alongside six undisclosed held-out FEM cases covering $1.10\times$ overloads and right-side landing and steering reversals.
An isolated child process rebuilds the solid via clean STEP export, verifies all ten load cases, and normalizes feasible mass against the $1{,}505.9$~g reference solid, scoring Gemini~4 Argon's $587.5$~g twin-arch fork at a Mass Efficiency reward of $2.56$.

\end{document}